\documentclass[letterpaper, 10 pt, conference]{ieeeconf}  
\IEEEoverridecommandlockouts                              
\usepackage[utf8]{inputenc}
\usepackage[T1]{fontenc}
\usepackage{amsmath}
\usepackage{amssymb}
\usepackage{graphicx}
\usepackage{booktabs} 
\usepackage{multirow}
\usepackage{makecell}
\usepackage{subcaption} 
\usepackage{stfloats}
\usepackage{float}

\usepackage[table]{xcolor}
\definecolor{rblue}{rgb}{0,0.5,1}
\definecolor{awesome}{rgb}{1.0, 0.13, 0.32}
\definecolor{hollywoodcerise}{rgb}{0.96, 0.0, 0.63}
\definecolor{lasallegreen}{rgb}{0.03, 0.47, 0.19}
\definecolor{hanpurple}{rgb}{0.32, 0.09, 0.98}
\definecolor{green(pigment)}{rgb}{0.0, 0.65, 0.31}

\makeatletter
\let\NAT@parse\undefined
\makeatother
\usepackage[pagebackref=false, breaklinks=true, colorlinks, bookmarks=false]{
        hyperref
}
\hypersetup{
        colorlinks=true,
        linkcolor={red},
        citecolor={hanpurple},
        urlcolor={magenta}
}

\title{\LARGE \bf
Robot Only Looks Once:\\Advancing ERP-Native Open-Vocabulary Panoramic Referring Segmentation for Embodied Target Acquisition and Inspection
}

\author{Yunxiao Yang$^{1}$, Kai Luo$^{2}$, Haoran Lin$^{2}$, Di Wen$^{3}$, Ruiping Liu$^{3}$, Kunyu Peng$^{3}$, and Kailun Yang$^{1,2,\dag}$
\thanks{This work was supported in part by the National Natural Science Foundation of China (Grant No. 62473139 and No. 62388101) and in part by the Hunan Provincial Research and Development Project (Grant No. 2025QK3019).}%
\thanks{$^{1}$The authors are with the College of Integrated Circuits, Hunan University, China (kailun.yang@hnu.edu.cn).}%
\thanks{$^{2}$The authors are with the School of Artificial Intelligence and Robotics and the National Engineering Research Center of Robot Visual Perception and Control Technology, Hunan University, China.}%
\thanks{$^{3}$The authors are with the Institute for Anthropomatics and Robotics, Karlsruhe Institute of Technology, Germany.}%
\thanks{$^{\dag}$Corresponding author: Kailun Yang.}
}

\begin{document}

\maketitle
\thispagestyle{empty}
\pagestyle{empty}

\begin{abstract}
Language-guided robotic inspection requires identifying a specific physical target before navigation, yet limited-field-of-view sensing may require exploratory robot motion. A single equirectangular projection (ERP) panorama provides omnidirectional coverage, but pixel-level grounding remains challenging due to instance ambiguity, panoramic geometry, and open-vocabulary generalization. We introduce Robot Only Looks Once (ROLO), a setting for grounding language-referred targets visible in one initial panorama. To enable this setting, we propose OV-PRS, an ERP-native open-vocabulary panoramic referring segmentation framework. OV-PRS integrates a panorama-native vision-language point prior and multi-layer features to guide class-agnostic mask proposals directly in ERP coordinates, followed by dual-path semantic alignment and learned ranking for instance selection. We also construct OV-PanoReferSeg, containing $4,968$ panoramas and $11,013$ referring instances across $405$ categories, with category-disjoint Base, Novel, and OOD partitions. OV-PRS achieves instance-averaged IoUs of $0.7554$, $0.5410$, and $0.4695$ on these partitions, respectively, improving the Base-Novel harmonic mean from $0.5552$ to $0.6305$ over the baseline. Real-world quadruped experiments demonstrate depth-assisted target localization and target-directed navigation following single-panorama grounding. The project page is at \url{https://cloudtenacity.github.io/ROLO}.
\end{abstract}


\section{Introduction}

Open-vocabulary panoramic referring segmentation aims to identify the pixel-level mask of an object described by a natural language expression in a 360{\textdegree} panorama.
Unlike category-level segmentation, referring segmentation requires distinguishing the intended instance through visual attributes and spatial relationships~\cite{hu2016segmentation}, while the open-vocabulary setting demands generalization beyond categories observed during training, supported by transferable vision-language representations~\cite{clip}.
Such capability is important for embodied inspection, where target categories cannot always be specified in advance~\cite{yokoyama2024hm3d_ovon}.
For example, during robotic fire-safety inspection~\cite{ginting2024seek}, a robot may be instructed to locate the specific fire extinguisher beside a doorway, even if this object category was absent from task-specific training.
This motivates open-vocabulary target grounding and the evaluation of generalization to unseen and rarely observed objects.
We investigate this problem under the Robot Only Looks Once (ROLO) setting, which focuses on grounding language-referred targets visible in a single initial panorama.

An equirectangular projection (ERP) panorama captures the surrounding scene from a single viewpoint, providing broad coverage for target acquisition.
While active target-search methods are valuable when targets are not observable~\cite{park2023zavis,li2026adaptive_look_around}, targets visible in the initial panorama motivate direct referring segmentation without an additional search stage.
Pixel-level masks can better isolate irregularly shaped objects, such as fences, whose bounding boxes may include background or neighboring structures.
By isolating pixels belonging to the referred instance, segmentation provides a more selective region for depth-assisted 3D target localization~\cite{conceptgraphs}.
Nevertheless, ERP panoramas introduce geometric challenges, including latitude-dependent distortion and horizontal wrap-around, which complicate the adaptation of perspective-based segmentation methods~\cite{zheng2024ops,omnisam}.

Existing approaches address related aspects of this problem but do not fully cover the considered task setting.
Referring segmentation methods achieve language-conditioned pixel-level grounding primarily in perspective images~\cite{lavt,lisa,detris}, while open-vocabulary panoramic segmentation methods focus on category-level recognition across panoramic scenes~\cite{zheng2024ops,guo2026embpass}.
PanoWorld~\cite{panoworld2026} advances panorama-native spatial understanding, whereas APRS~\cite{aprs} investigates panoramic referring through active viewpoint adjustment.
However, coarse spatial predictions or category-level segmentation alone do not resolve expression-specific instance segmentation in a single ERP panorama.
Moreover, existing panoramic referring resources~\cite{cirik2020refer360,aprs} lack publicly available pixel-level referring masks.
The lack of category-disjoint evaluation in these resources further limits systematic assessment of open-vocabulary generalization, particularly for unseen and extremely rare categories.

\begin{figure*}[!t]
   \centering
   \includegraphics[width=0.95\textwidth]{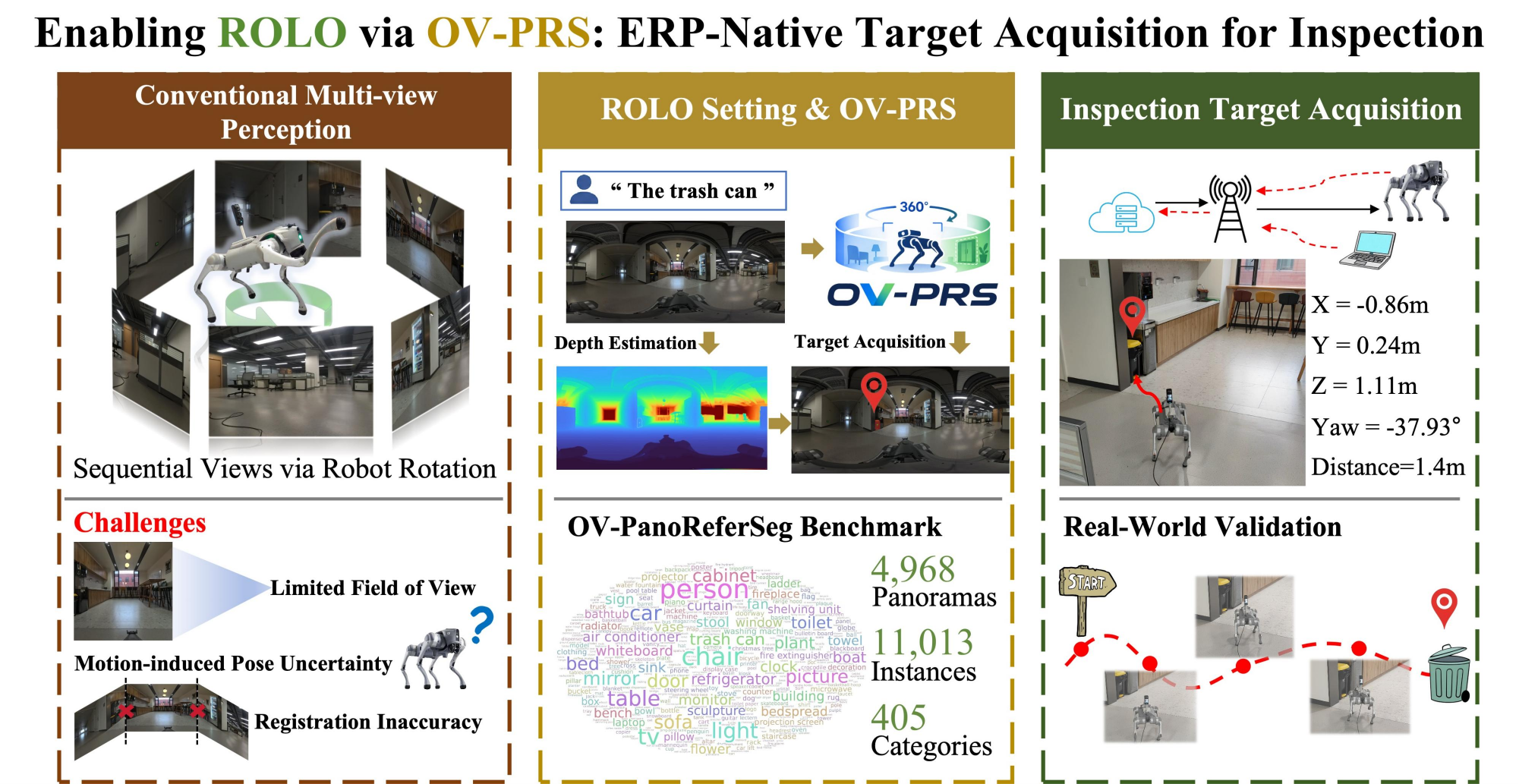}
   \caption{Overview of Robot Only Looks Once (ROLO) for open-vocabulary panoramic referring segmentation and embodied inspection.
   Left: Limited field-of-view sensing may require additional observations to locate a target.
   Middle: OV-PRS identifies the referred instance from a single ERP panorama, supported by the OV-PanoReferSeg benchmark.
   Right: The resulting target mask supports depth-assisted spatial localization and quadruped inspection.}
   \label{fig:teaser}
\end{figure*}

To address these limitations, we develop OV-PRS, an ERP-native open-vocabulary panoramic referring segmentation framework for the ROLO setting.
OV-PRS employs a panoramic vision-language model to predict a language-conditioned spatial point prior, which guides class-agnostic mask proposals in ERP coordinates.
Dual-path semantic alignment and a learnable ranker then distinguish the referred instance among candidate masks.
By preserving the ERP representation during mask proposal generation, OV-PRS incorporates panoramic spatial characteristics without relying on perspective-view decomposition for mask prediction.
For embodied inspection, the selected mask can be combined with panoramic depth to estimate an approximate 3D target position, demonstrating a downstream application of pixel-level grounding.
Fig.~\ref{fig:teaser} illustrates the proposed framework and its robotic deployment.

To systematically evaluate this capability, we establish OV-PanoReferSeg, a pixel-level benchmark comprising $4,968$ panoramas and $11,013$ referring instances across $405$ categories.
Its category-disjoint Base, Novel, and out-of-distribution (OOD) partitions evaluate performance on seen, unseen, and extremely rare held-out categories, respectively.
Our main contributions are:
\begin{itemize}
    \item We introduce the \textbf{Robot Only Looks Once (ROLO)} setting for grounding language-referred targets visible in a single initial panorama, and demonstrate its applicability to embodied inspection.

    \item We develop \textbf{OV-PRS}, an ERP-native open-vocabulary panoramic referring segmentation framework integrating point-guided mask proposals, dual-path semantic alignment, and learned instance ranking.

    \item We establish \textbf{OV-PanoReferSeg}, a pixel-level panoramic referring benchmark with category-disjoint Base/Novel/OOD partitions.
    OV-PRS improves the Base-Novel harmonic IoU from $0.5552$ to $0.6305$ over PanoWorld+SAM3, while achieving improved performance on unseen and extremely rare categories.
\end{itemize}

\section{Related Work}

\subsection{Embodied Target Acquisition and Panoramic Perception}

Existing approaches to language-guided target acquisition differ in their observation strategies and spatial representations.
Vision-and-language navigation and open-vocabulary object-goal navigation commonly rely on sequential observations to update spatial estimates~\cite{anderson2018vln, yokoyama2024hm3d_ovon}.
Object-centric navigation methods such as VLPG-Nav~\cite{arul2024vlpgnav} further incorporate visual-language pose graphs and object localization maps to support navigation.
Building on active perception~\cite{bajcsy1988active}, ZAVIS~\cite{park2023zavis} explicitly selects observations during zero-shot visual search.
Panoramic perception has been explored for robot navigation and target tracking~\cite{wang2024enhanced, wang2026panovln, qi2026unitrackpla}, with recent studies further investigating panoramic-aware instructional semantics and adaptive viewpoint selection~\cite{dai2026thinkmatter, li2026adaptive_look_around}.
These studies emphasize different strategies for navigation and target discovery, whereas ROLO focuses on grounding the referred instance from an initial panoramic observation before target-directed navigation.

\subsection{Open-Vocabulary and Panoramic Referring Segmentation}

Referring image segmentation identifies pixel-level regions specified by natural language expressions~\cite{hu2016segmentation, ye2019cross}.
Transformer-based methods enhance vision-language interactions and instance discrimination~\cite{crf, lavt, cgformer}, while LISA~\cite{lisa} and GLaMM~\cite{glamm} extend multimodal language models to pixel-level grounding.
Related visual grounding methods establish language-image correspondences through region or bounding-box localization~\cite{refclip, transvg, glip, groundingdino}.
CLIP~\cite{clip} and MaskCLIP~\cite{maskclip} provide transferable visual-semantic representations for text-conditioned and open-vocabulary segmentation~\cite{clipseg, ovseg, san, cats}.
Mask2Former~\cite{mask2former} provides a general mask-based architecture, while SAM~\cite{sam} and SAM3~\cite{sam3} advance promptable and concept-driven segmentation.

Extending these capabilities to ERP panoramas introduces considerations for spatial representation and instance discrimination.
OPS~\cite{zheng2024ops} and EmbPASS~\cite{guo2026embpass} investigate open-vocabulary panoramic segmentation, while OmniSAM~\cite{omnisam} and PASI~\cite{kirilov2026pasi} explore panoramic mask prediction and instance segmentation.
PanoWorld~\cite{panoworld2026} advances panorama-native spatial understanding, whereas Dense360~\cite{dense360} investigates panoramic language grounding and PanoGrounder~\cite{jung2026panogrounder} addresses 3D object grounding through panoramic representations.
APRS~\cite{aprs} studies panoramic referring segmentation through active viewpoint adjustment and sequential target search.
OV-PRS leverages transferable vision-language knowledge for open-vocabulary, pixel-level referring segmentation from a single ERP panorama while retaining panoramic input-output coordinates.

\subsection{Panoramic Referring Benchmarks}

\begin{table}[!t]
\centering
\caption{Comparison of representative benchmarks.
Pixel masks refer to publicly available annotations.
Category counts follow the label definitions of each dataset.}
\label{tab:dataset_comparison}
\scriptsize
\setlength{\tabcolsep}{2.8pt}
\renewcommand{\arraystretch}{1.2}
\begin{tabular}{lccccc}
\toprule
Dataset
& \makecell{$360^\circ$ \\ Scenes}
& \makecell{Language \\ Referring}
& \makecell{Public \\ Pixel Masks}
& \makecell{Category- \\ disjoint}
& \makecell{Categories} \\
\midrule
RefCOCO~\cite{yu2016modeling}
& $\times$ & \checkmark & \checkmark & $\times$ & 80 \\

Refer360{\textdegree}~\cite{cirik2020refer360}
& \checkmark & \checkmark & $\times$ & $\times$ & -- \\

APRS~\cite{aprs}
& \checkmark & \checkmark & $\times$ & $\times$ & -- \\

Waymo~\cite{mei2022waymo}
& \checkmark & $\times$ & \checkmark & $\times$ & 28 \\

ToF-360~\cite{kanayama2025tof360}
& \checkmark & $\times$ & \checkmark & $\times$ & 39 \\

EmbPASS~\cite{guo2026embpass}
& \checkmark & $\times$ & \checkmark & $\times$ & 19 \\

\midrule
\textbf{Ours}
& \checkmark & \checkmark & \checkmark
& \checkmark & \textbf{405} \\
\bottomrule
\end{tabular}
\end{table}

Existing benchmarks offer different forms of supervision for panoramic perception and language grounding.
RefCOCO~\cite{yu2016modeling} supports referring segmentation in perspective images, while Refer360{\textdegree}~\cite{cirik2020refer360} provides panoramic referring annotations without pixel-level masks.
APRS~\cite{aprs} introduces active panoramic referring segmentation, although its publicly released dataset provides target locations and bounding boxes rather than pixel-level mask annotations.
Waymo~\cite{mei2022waymo}, ToF-360~\cite{kanayama2025tof360}, and EmbPASS~\cite{guo2026embpass} provide panoramic pixel-level annotations without instance-specific referring expressions.
Dense360~\cite{dense360} further supports panoramic language understanding but does not establish category-disjoint pixel-level referring splits.
As summarized in Table~\ref{tab:dataset_comparison}, these differences motivate OV-PanoReferSeg as a benchmark for open-vocabulary panoramic referring segmentation, complementing the ERP-native grounding capabilities of OV-PRS.

\section{OV-PanoReferSeg: Benchmark Construction and Evaluation}

\subsection{Task Definition}
To evaluate open-vocabulary, instance-level referring segmentation in ERP panoramas, we establish OV-PanoReferSeg.
Given an ERP image $I \in \mathbb{R}^{H \times W \times 3}$ and a natural language referring expression $Q$, the task is to predict the binary mask $\hat{M} \in \{0,1\}^{H \times W}$ of the referred instance:
\begin{equation}
    \hat{M} = f_{\theta}(I,Q),
\end{equation}
where $\theta$ denotes the segmentation model parameters.
Beyond category recognition, the model must identify the specified instance through visual attributes and spatial relationships within the panoramic scene.
The resulting pixel-level masks can be associated with depth estimates to support subsequent robotic target localization.
To assess open-vocabulary generalization, we establish category-disjoint Base, Novel, and OOD partitions, covering seen categories and two groups of unseen categories with different instance frequencies.

\subsection{Dataset Construction and Statistics}
We construct OV-PanoReferSeg from APRS~\cite{aprs} panoramic images and referring annotations by adding pixel-level masks.
For each instance, an LLM extracts the core target word, which is manually verified and used alongside the original bounding box as semantic and geometric prompts for SAM3~\cite{sam3}, respectively.
Human annotators inspect and correct the masks, while synonymous words are consolidated into unified categories.

\begin{table}[!t]
\caption{Statistics of OV-PanoReferSeg.}
\label{table:dataset}
\begin{center}
\begin{tabular}{lccc}
\toprule
Split & Instances & Categories & Area Ratio \\
\midrule
base\_train & 7,677 & 74 & 1.55\% \\
base\_test & 1,956 & 74 & 1.61\% \\
novel & 1,107 & 120 & 1.50\% \\
OOD & 273 & 211 & 2.12\% \\
\bottomrule
\end{tabular}
\end{center}
\end{table}

\begin{figure}[!t]
    \centering
    \includegraphics[width=0.9\columnwidth]{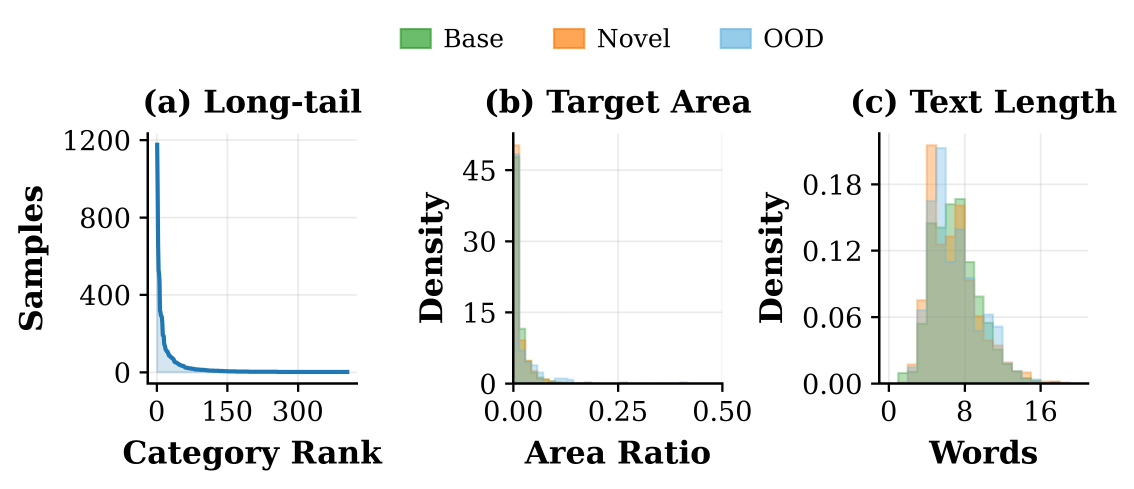}
    \caption{Statistical distributions of OV-PanoReferSeg.
    (a) Object categories.
    (b) Target area ratios.
    (c) Referring expression lengths.}
    \label{fig:dataset_stats}
\end{figure}

We adopt frequency-aware, category-disjoint Base/Novel/OOD partitions based on per-category instance counts $n_c$.
Categories with $n_c {\geq} 50$ are assigned to Base; those with $10 {\leq} n_c {<} 50$ are randomly divided approximately equally between Base and Novel at the category level using seed $42$.
Categories with $3{\leq}n_c{<}10$ are assigned to Novel, while those with $n_c {<} 3$ constitute OOD.
Base is split into training and testing subsets with shared categories, whereas Novel and OOD evaluate generalization to unseen and extremely rare categories, respectively.

As summarized in Table~\ref{table:dataset}, OV-PanoReferSeg comprises $4,968$ panoramas and $11,013$ referring instances across $405$ categories ($74$ Base, $120$ Novel, and $211$ OOD).
As illustrated in Fig.~\ref{fig:dataset_stats}, referring expressions average $35$ characters, with over $50\%$ containing spatial prepositions.
Mean mask area ratios range from $1.50\%$ to $2.12\%$ across partitions, and up to $2.2\%$ of OOD instances cross the horizontal ERP boundary.
These statistics highlight challenges in fine-grained instance localization, spatial referring, and long-tail generalization for robotic perception.

\begin{figure}[!t]
    \centering
    \includegraphics[width=0.9\columnwidth]{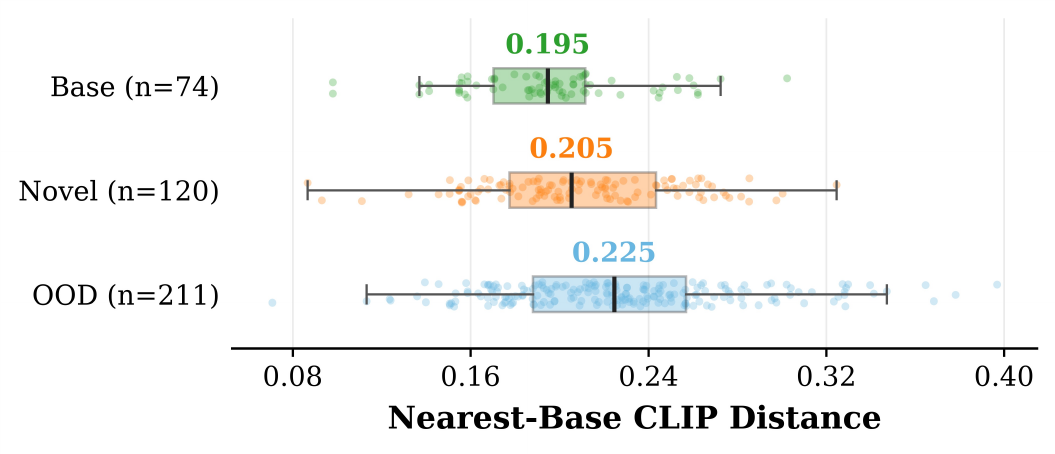}
    \caption{Semantic distances to the nearest Base category using CLIP text embeddings, with leave-one-out matching for Base.
    Boxes show interquartile ranges, center lines denote medians, and dots represent individual categories.}
    \label{fig:semantic_shift}
\end{figure}

To further characterize the semantic differences among the category-disjoint splits, we measure the nearest-Base cosine distance using CLIP text embeddings.
As shown in Fig.~\ref{fig:semantic_shift}, the median distance increases from $0.195$ for Base (leave-one-out) to $0.205$ for Novel and $0.225$ for OOD.
Although the distributions overlap substantially, the increasing distances indicate a gradual category-level semantic separation from the Base vocabulary, particularly for OOD categories.

\subsection{Evaluation Metrics}
Following referring image segmentation practice~\cite{lavt}, we evaluate the top-1 predicted mask using intersection over union (IoU) and report instance-averaged IoU (InstIoU) across Base, Novel, and OOD.
To account for category imbalance, we additionally report category-level Macro IoU on Novel and OOD, obtained by averaging instance IoUs within each category and then averaging equally across categories.
Following the seen/unseen evaluation principle in generalized zero-shot learning~\cite{xian2019zero}, we report the harmonic mean $H_{B,N}$ of Base and Novel InstIoU to assess balanced generalization.
OOD IoU is reported separately to evaluate performance on extremely rare, unseen categories.

\section{Method}

\begin{figure*}[!t]
   \centering
   \includegraphics[width=0.83\textwidth]{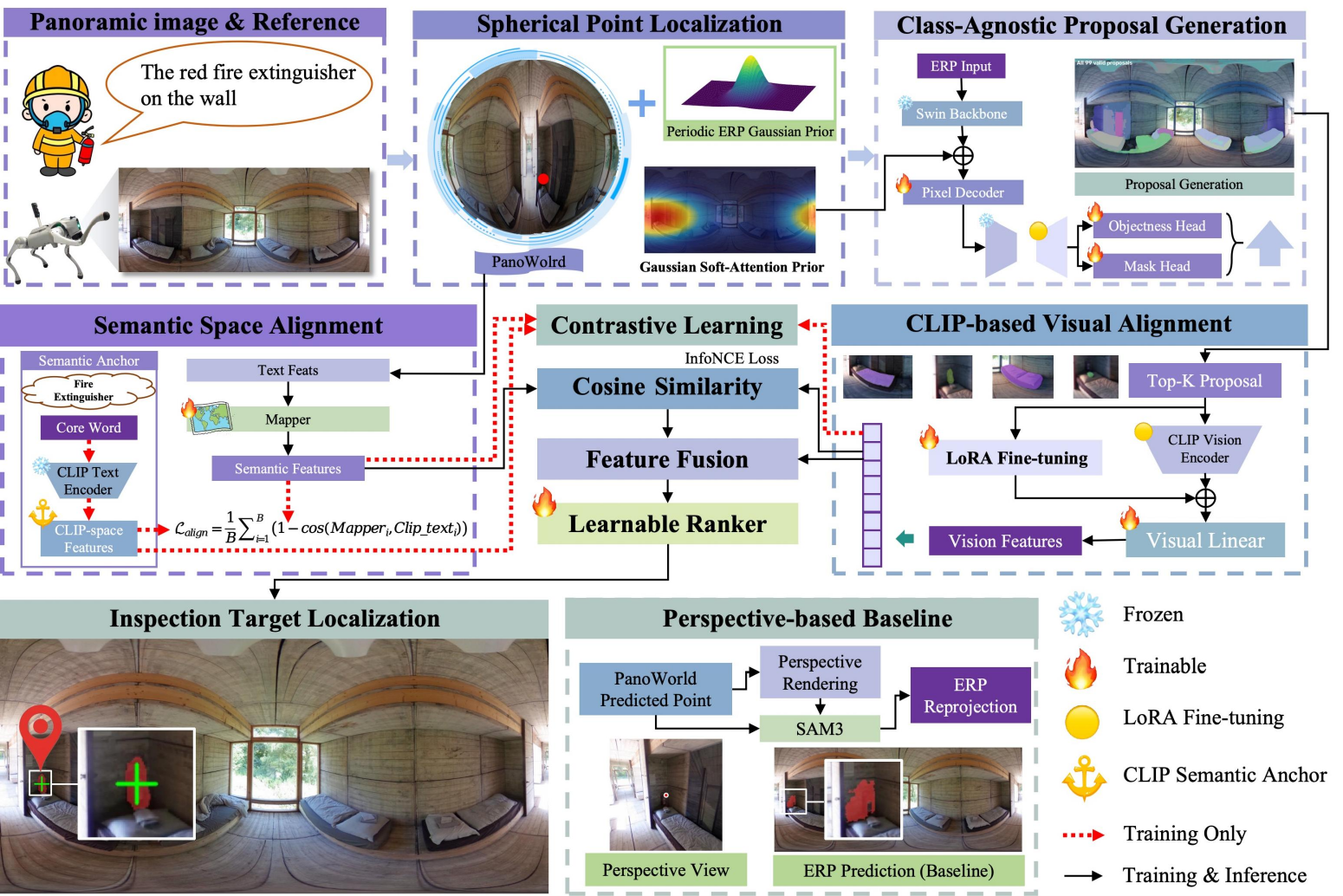} 
   \caption{Overview of OV-PRS and the perspective-based baseline.
   Spherical Point Localization and Class-Agnostic Proposal Generation form the point prior and proposal stage.
   Semantic Space Alignment and CLIP-based Visual Alignment constitute the dual-path semantic alignment, followed by the Learnable Ranker for instance selection.}
   \label{fig:pipeline}
\end{figure*}

\subsection{Overview}
As illustrated in Fig.~\ref{fig:pipeline}, OV-PRS grounds language-referred targets from a single ERP panorama through spatially guided mask proposals, dual-path semantic alignment, and learned instance ranking.
Unlike the perspective-based baseline, which segments a rendered perspective view, OV-PRS integrates panoramic features and generates mask proposals directly in ERP coordinates.
The selected mask is combined with panoramic depth for approximate 3D target localization.
To reduce onboard computation, cloud-assisted grounding runs once on a remote GPU server, followed by onboard navigation without further remote inference.

\subsection{Point Prior and Proposals}
To preserve panoramic spatial correspondence, we guide ERP-native mask proposals with a horizontally periodic spatial prior.
Given the full referring expression, PanoWorld~\cite{panoworld2026} predicts a spherical reference point $(\mathrm{yaw},\mathrm{pitch})$ based on appearance attributes and spatial relations, and extracts multi-layer visual features $F^l$ ($l\in\{2,13,24\}$) at a resolution of $60\times120$.
The point is mapped to normalized ERP coordinates $(x_0,y_0)$, where $x_0=(\mathrm{yaw}+\pi)/(2\pi)$ and $y_0=(\pi/2-\mathrm{pitch})/\pi$.
We construct a spatial Gaussian prior:
\begin{equation}
A(x,y)=\exp\left(
-\frac{d_x^2}{2\sigma_x^2}
-\frac{d_y^2}{2\sigma_y^2}
\right),
\end{equation}
where $d_x=\min(|x-x_0|,1-|x-x_0|)$ accounts for horizontal ERP periodicity, $d_y=|y-y_0|$, and $\sigma_x=\sigma_y=0.15$.
This periodic distance allows the prior to remain continuous across the ERP boundary.

The fused features are modulated by the spatial prior:
\begin{equation}
U=\mathcal{F}(\{F^l\})\odot
\big((1-\alpha)+\alpha A\big),
\end{equation}
where $\mathcal{F}$ denotes feature fusion and $\alpha=0.5$.
We adopt Mask2Former~\cite{mask2former} for its ability to generate instance-level mask candidates.
The modulated features $U$ are added to its first-stage pixel decoder features to combine local visual details with panoramic spatial cues for class-agnostic mask generation in ERP coordinates.

\subsection{Dual-Path Semantic Alignment}
To distinguish the referred target from visually similar proposals, we align proposal-level visual features with language-conditioned representations.
For the $k$-th candidate mask, we encode its ERP region crop with circular padding at horizontal boundaries using the CLIP vision encoder~\cite{clip}, obtaining a visual embedding $v_k$.
A lightweight Mapper $M$ projects PanoWorld's expression-conditioned contextual feature $f_{\mathrm{pw}}$ into the CLIP space, yielding a semantic anchor $z=M(f_{\mathrm{pw}})$.
The CLIP text embedding $t$ of the core target word provides category-level supervision during training.

To reduce sensitivity to imperfect proposals during training, we construct a positive feature $v_{\mathrm{pos}}=\beta v_{\mathrm{prop}}+(1-\beta)v_{\mathrm{gt}}$, where $v_{\mathrm{prop}}$ and $v_{\mathrm{gt}}$ denote the best-matching proposal and ground-truth region features.
The weight $\beta$ increases linearly from $0$ to $1$ as proposal IoU rises from $0.4$ to $0.8$.
Features from proposals with low IoU against the ground-truth mask serve as negatives.
At inference, visual features are extracted from predicted regions.

Three complementary objectives supervise the alignment.
A cosine loss $\mathcal{L}_{\mathrm{align}}=1-\cos(z,t)$ aligns contextual and target-word semantics.
An InfoNCE loss $\mathcal{L}_{\mathrm{clip}}$ contrasts $v_{\mathrm{pos}}$ against proposal negatives using $t$ as the anchor, while $\mathcal{L}_{\mathrm{region}}$ aligns $z$ with the ground-truth region against proposal negatives.
Together, these objectives connect panoramic context, target semantics, and instance-level visual evidence.

\subsection{Learnable Ranker}
Each proposal is represented by cosine similarity between $z$ and $v_k$, mask geometry, correspondence to PanoWorld's predicted point, and proposal confidence.
A lightweight MLP predicts a ranking score $r_k$, optimized with the pairwise loss
\begin{equation}
\mathcal{L}_{\mathrm{rank}}
=-\sum_{(i,j)\in\mathcal{P}}
\log\sigma(r_i-r_j),
\end{equation}
where $\sigma$ is the sigmoid function and $(i,j)\in\mathcal{P}$ if the ground-truth IoU of proposal $i$ exceeds that of proposal $j$ by more than $0.05$.
The highest-ranked proposal is selected as the referred instance mask.

\subsection{Progressive Multi-Stage Training}
We progressively optimize spatial grounding, semantic alignment, and instance ranking in three stages.
\textbf{Stage 1: Spatial Grounding.}
The Mask2Former proposal generator and prior fusion module are trained using the segmentation loss~\cite{mask2former}.
\textbf{Stage 2: Dual-Path Alignment.}
The Mapper is first optimized using $\mathcal{L}_{\mathrm{align}}$, followed by joint training of the Mapper, visual projection, and CLIP LoRA using all three alignment objectives.
\textbf{Stage 3: Ranker Training.}
The aligned semantic representations are frozen, and the lightweight ranker is optimized using $\mathcal{L}_{\mathrm{rank}}$.

\section{Experiments}
\subsection{Implementation Details}
We implement OV-PRS in PyTorch and train it on a single NVIDIA RTX 3090 GPU.
Unless otherwise specified, all experiments use $1024 {\times} 512$ ERP images ($W {\times} H$).
All stages are trained for $30$ epochs using the AdamW optimizer with a weight decay of $0.05$.
The learning rates for the Mapper, Mask2Former, CLIP LoRA, prior fusion module, and visual projection are set to $1 {\times} 10^{-4}$, $5 {\times} 10^{-5}$, $1 {\times} 10^{-5}$, $1 {\times} 10^{-4}$, and $1 {\times} 10^{-4}$, respectively; the ranker uses $1 {\times} 10^{-3}$.
Batch sizes are $4$ in Stage 1, $16$ and $2$ in the two steps of Stage 2, respectively, and $16$ in Stage 3.

We compare against PanoWorld+SAM3 and DETRIS~\cite{detris}.
As illustrated in the lower-right panel of Fig.~\ref{fig:pipeline}, the zero-shot PanoWorld+SAM3 baseline predicts a spherical target point, renders a $75^\circ$ perspective view centered on the prediction, and applies point-prompted SAM3 segmentation.
The highest-scoring mask is subsequently reprojected into ERP coordinates with morphological hole filling.
The influence of perspective FOV is examined in Table~\ref{table:fov}.
For cross-category evaluation, DETRIS is fine-tuned on base\_train and evaluated on Base, Novel, and OOD.

Table~\ref{table:latency} reports inference latency.
At $768{\times}384$ resolution, the complete grounding pipeline takes $1.42\,\mathrm{s}$ with a peak memory of $20.3\,\mathrm{GB}$.
This computational cost is confined to initial cloud-based grounding, followed by onboard navigation.

\begin{table}[!t]
\caption{Model inference latency.}
\label{table:latency}
\centering
\begin{tabular}{lccc}
\toprule
Input Resolution & PanoWorld (s) & M2F+Ranker (s) & Total (s) \\
\midrule
$2048 \times 1024$ & 1.89 & 0.44 & 2.33 \\
$1024 \times 512$  & 1.07 & 0.44 & 1.51 \\
$768 \times 384$   & 0.98 & 0.44 & 1.42 \\
\bottomrule
\end{tabular}
\end{table}

\subsection{Main Results}

Table~\ref{table:main} compares OV-PRS with representative baselines across Base, Novel, and OOD categories.
OV-PRS achieves instance-averaged IoUs of $0.7554$, $0.5410$, and $0.4695$, respectively, with a Base--Novel harmonic mean of $0.6305$.
Compared with PanoWorld+SAM3, OV-PRS improves Base, Novel, and OOD IoU by $13.35$, $3.96$, and $7.28$ percentage points, respectively, and increases $H_{B,N}$ by $7.53$ percentage points.
Although DETRIS achieves competitive performance on Base, its IoU drops to $0.1866$ on Novel and $0.2352$ on OOD, highlighting the challenges of cross-category generalization in panoramic referring segmentation.
OV-PRS further improves category-level Macro IoU on Novel and OOD ($0.5251$ and $0.4610$ versus $0.4709$ and $0.3827$ for PanoWorld+SAM3), demonstrating its effectiveness across sparsely represented unseen categories.

The comparison with PanoWorld+SAM3 highlights the importance of representation consistency between panoramic understanding and pixel-level segmentation.
As illustrated in Fig.~\ref{fig:pipeline}, the baseline predicts masks in a point-centered perspective view before ERP reprojection, introducing differences in geometric parameterization and spatial sampling that may complicate spatial correspondence.
In contrast, OV-PRS integrates multi-layer panoramic features and a horizontally periodic point prior to generate mask proposals directly in ERP coordinates.
Dual-path semantic alignment and learned ranking further combine contextual, visual, and geometric cues for instance selection.
The improvements across Base, Novel, and OOD, together with the latitude-stratified results, support the effectiveness of this ERP-native design.

\begin{table}[!t]
\caption{Main comparison on OV-PanoReferSeg.
Base, Novel, and OOD report instance-averaged IoU;
$H_{B,N}$ is the Base--Novel harmonic mean.}
\label{table:main}
\centering
\setlength{\tabcolsep}{4pt}
\begin{tabular}{llcccc}
\toprule
Method & Protocol & Base & Novel & OOD & $H_{B,N}$ \\
\midrule
PanoWorld+SAM3 & Zero-shot & 0.6219 & 0.5014 & 0.3967 & 0.5552 \\
DETRIS~\cite{detris} & Cross-cat. & 0.6352 & 0.1866 & 0.2352 & 0.2884 \\
Ours & Cross-cat. & \textbf{0.7554} & \textbf{0.5410} & \textbf{0.4695} & \textbf{0.6305} \\
\bottomrule
\end{tabular}
\end{table}

\begin{figure*}[!t]
   \centering
   \includegraphics[width=0.95\textwidth]{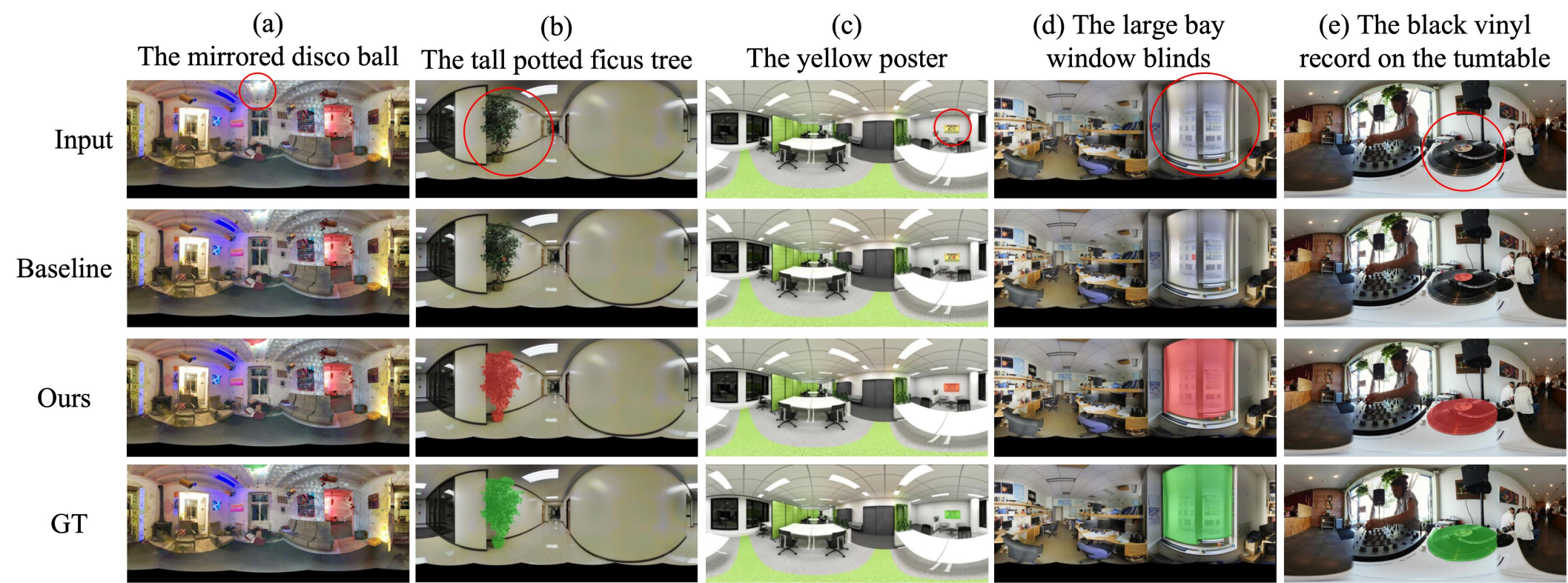}
   \caption{Qualitative comparison of OV-PRS and PanoWorld+SAM3
   on Novel and OOD categories, including high-latitude targets,
   varying object scales, and targets near ERP boundaries.}
   \label{fig:visual}
\end{figure*}

\begin{table}[!t]
\caption{Perspective FOV analysis for PanoWorld+SAM3, evaluated using instance-averaged IoU.}
\label{table:fov}
\centering
\begin{tabular}{lcccc}
\toprule
FOV & Base & Novel & OOD & $H_{B,N}$ \\
\midrule
$60^\circ$  & 0.6095 & 0.5024 & 0.3851 & 0.5508 \\
$75^\circ$  & 0.6219 & 0.5014 & 0.3967 & \textbf{0.5552} \\
$90^\circ$  & 0.6133 & 0.4976 & 0.3954 & 0.5494 \\
$105^\circ$ & 0.6085 & 0.4902 & 0.3883 & 0.5430 \\
$120^\circ$ & 0.5995 & 0.4757 & 0.3986 & 0.5305 \\
\bottomrule
\end{tabular}
\end{table}

Table~\ref{table:fov} examines the sensitivity of PanoWorld+SAM3 to the perspective field of view (FOV).
Among the evaluated settings, $75^\circ$ achieves the highest Base--Novel harmonic IoU of $0.5552$.
Fig.~\ref{fig:visual} presents qualitative comparisons across varying object scales, panoramic latitudes, and ERP boundary regions.
Together with the latitude-stratified results in Table~\ref{table:physical}, these observations further characterize the performance of OV-PRS under challenging panoramic conditions.

\subsection{Panoramic Latitude Analysis}
Table~\ref{table:physical} evaluates grounding across panoramic latitudes.
OV-PRS outperforms the baseline in both high- and low-latitude regions on all three splits.
For high-latitude Base targets, IoU increases from $0.4615$ to $0.7662$, with consistent improvements on Novel and OOD.
These results support effective single-panorama target
grounding across the evaluated panoramic regions.

\begin{table}[!t]
\caption{Instance-averaged IoU across panoramic latitudes. High: $\lvert\mathrm{pitch}\rvert > 45^\circ$; Low: $\lvert\mathrm{pitch}\rvert < 20^\circ$. $n$ denotes the number of instances.}
\label{table:physical}
\centering
\begin{tabular}{llccc}
\toprule
Split & Region & Baseline & Ours & $n$ \\
\midrule
\multirow{2}{*}{Base}
 & High Lat. & 0.4615 & \textbf{0.7662} & 162 \\
 & Low Lat. & 0.6036 & \textbf{0.7462} & 1078 \\
\midrule
\multirow{2}{*}{Novel}
 & High Lat. & 0.3242 & \textbf{0.3870} & 131 \\
 & Low Lat. & 0.4993 & \textbf{0.5557} & 583 \\
\midrule
\multirow{2}{*}{OOD}
 & High Lat. & 0.3167 & \textbf{0.4035} & 37 \\
 & Low Lat. & 0.4107 & \textbf{0.4611} & 128 \\
\bottomrule
\end{tabular}
\end{table}

\subsection{Ablation Studies}
Table~\ref{table:ablation} summarizes the contributions of the ranking mechanism, spatial point prior, and dual-path semantic alignment.
Replacing the learnable ranker with cosine-only selection or handcrafted fusion reduces $H_{B,N}$ from $0.6305$ to $0.5055$ and $0.5456$, respectively.
Removing the spatial prior reduces $H_{B,N}$ to $0.3984$, while a fixed ERP-center prior further decreases it to $0.2614$, highlighting the importance of language-conditioned spatial guidance.
The alignment ablations show complementary effects: visual alignment benefits Base performance, whereas text alignment contributes more strongly to generalization on Novel and OOD.

\begin{table}[!t]
\caption{Ablation studies.}
\label{table:ablation}
\centering
\setlength{\tabcolsep}{4pt}
\begin{tabular}{lcccc}
\toprule
Configuration & Base & Novel & OOD & $H_{B,N}$ \\
\midrule
\multicolumn{5}{l}{\textit{Ranking Mechanism}} \\
Cosine Only & 0.6806 & 0.4021 & 0.3393 & 0.5055 \\
Handcrafted Fusion & 0.7052 & 0.4450 & 0.3786 & 0.5456 \\
\midrule
\multicolumn{5}{l}{\textit{Spatial Point Prior}} \\
w/o Prior & 0.5905 & 0.3006 & 0.3153 & 0.3984 \\
Fixed Center & 0.4607 & 0.1824 & 0.2079 & 0.2614 \\
\midrule
\multicolumn{5}{l}{\textit{Dual-Path Semantic Alignment}} \\
w/o Vision Align & 0.7175 & 0.5267 & 0.4353 & 0.6074 \\
w/o Text Align & \textbf{0.7560} & 0.5020 & 0.4147 & 0.6033 \\
w/o Both & 0.7198 & 0.5283 & 0.4460 & 0.6094 \\
\midrule
Full (Ours) & 0.7554 & \textbf{0.5410} & \textbf{0.4695} & \textbf{0.6305} \\
\bottomrule
\end{tabular}
\end{table}

\subsection{Proposal Quality and Point Localization Analysis}
We further examine proposal quality and spatial point accuracy for single-observation grounding.
Table~\ref{table:oracle} shows that the learnable ranker achieves $93.0\%$, $85.6\%$, and $85.1\%$ of the Top-5 oracle performance on Base, Novel, and OOD.
As shown in Table~\ref{table:hit}, PanoWorld's Hit@20 decreases from $89.83\%$ on Base to $84.62\%$ on OOD.
This motivates our Gaussian prior, which guides mask proposals over a spatial neighborhood instead of relying on an exact point prediction.

\begin{table}[!t]
\caption{Proposal oracle IoU and ranking efficiency. Efficiency is the ratio of ranker IoU to Top-5 oracle IoU.}
\label{table:oracle}
\centering
\begin{tabular}{lccccc}
\toprule
Split & $N$ & Ranker & Top-5 Or. & Top-10 Or. & Eff. \\
\midrule
Base & 1956 & 0.7554 & 0.8126 & 0.8223 & 93.0\% \\
Novel & 1107 & 0.5410 & 0.6323 & 0.6400 & 85.6\% \\
OOD & 273 & 0.4695 & 0.5520 & 0.5589 & 85.1\% \\
\bottomrule
\end{tabular}
\end{table}

\begin{table}[!t]
\caption{PanoWorld point localization accuracy.
Hit@$r$ denotes the fraction of predicted points within ground-truth masks dilated by $r$ pixels.
Dist denotes the mean localization distance in pixels.}
\label{table:hit}
\centering
\begin{tabular}{lccccc}
\toprule
Split & $N$ & Hit@0 & Hit@10 & Hit@20 & Dist \\
\midrule
Base & 1956 & 74.90\% & 86.86\% & 89.83\% & 15.61 \\
Novel & 1107 & 68.47\% & 82.93\% & 87.35\% & 17.96 \\
OOD & 273 & 59.34\% & 76.19\% & 84.62\% & 19.03 \\
\bottomrule
\end{tabular}
\end{table}

\subsection{Real-World Inspection Deployment}
We evaluate OV-PRS for language-guided inspection target acquisition using a Unitree GO2 EDU quadruped equipped with an Insta360 X4 panoramic camera.
A single ERP panorama is processed by cloud-based OV-PRS, and its predicted mask is combined with relative depth from DA360~\cite{da360}.
Metric scale is approximated using the known camera-to-bracket distance of a rigid inverted T-shaped mount, which remains fixed during quadruped motion.
Masked pixels are back-projected into the camera frame along their spherical viewing directions, and their coordinate-wise median estimates the 3D target position.
The robot then rotates toward the estimated target bearing and moves forward using odometry feedback.

\begin{figure*}[!t]
   \centering
   \includegraphics[width=0.95\textwidth]{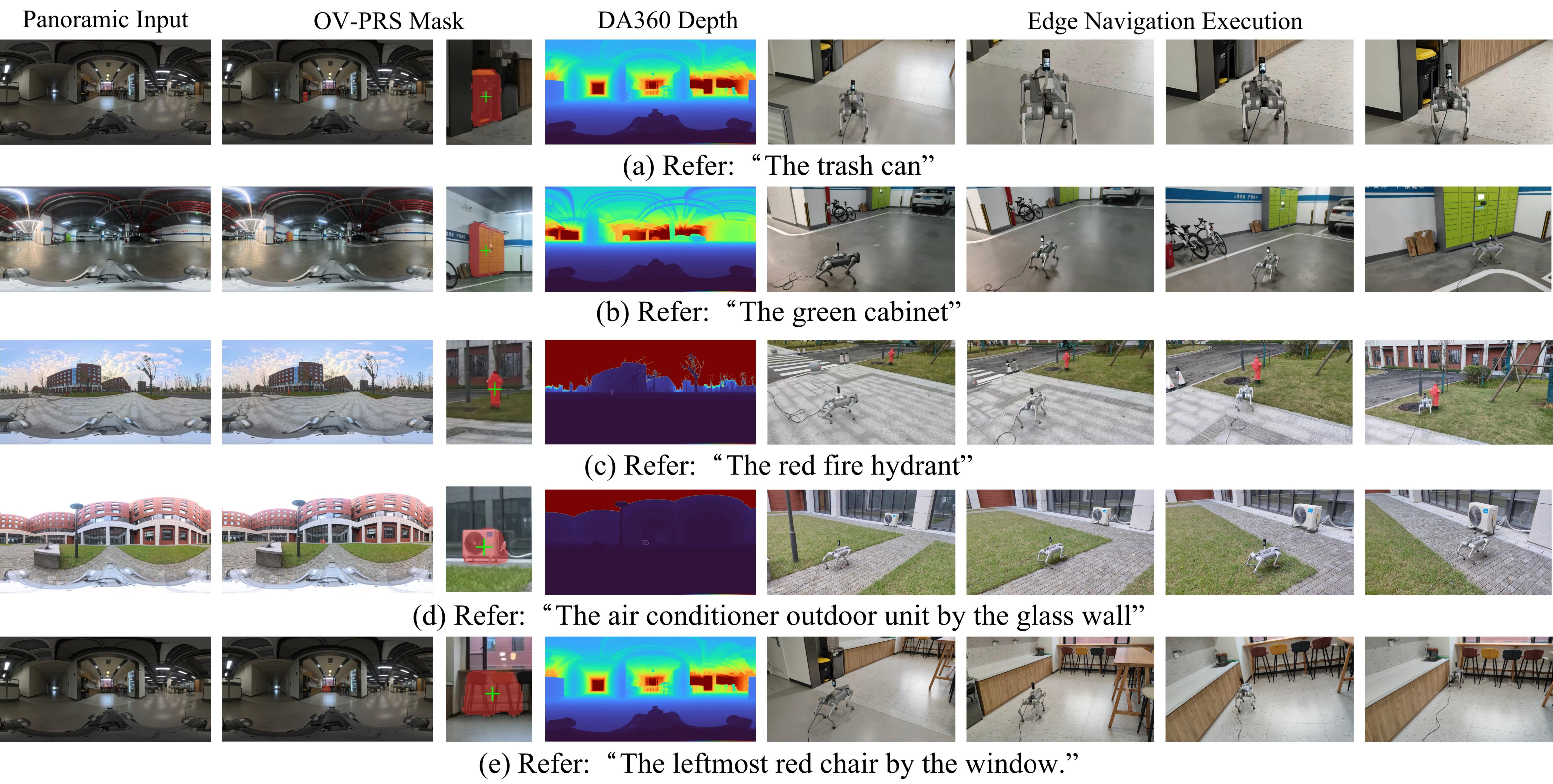}
   \caption{Real-world inspection target acquisition using OV-PRS on a Unitree GO2 EDU across indoor and outdoor environments.}
   \label{fig:go2}
\end{figure*}

As shown in Fig.~\ref{fig:go2}, the robot approaches the referred inspection targets in indoor and outdoor environments.
Across five trials, all targets are reached, while OV-PRS segments only the intended instance in four.
In the pantry chair case (Fig.~\ref{fig:go2}(e)), the mask covers both the red chair and an adjacent yellow chair, yet the robot reaches the intended target.

\begin{table}[!t]
    \centering
    \caption{Comparison of single-panorama and limited-FOV
    target acquisition on real-world inspection scenes.}
    \label{tab:real_world_comparison}
    \setlength{\tabcolsep}{4pt}
    \begin{tabular}{lcccc}
        \toprule
        Method & Views $\downarrow$
        & UTA $\uparrow$
        & MAE $\downarrow$
        & MARE $\downarrow$ \\
        & & & (m) & (\%) \\
        \midrule
        Perspective & 6 & 4/5 & 1.263 & 29.17 \\
        Panoramic (Ours) & \textbf{1} & 4/5
        & \textbf{0.749} & \textbf{14.44} \\
        \bottomrule
    \end{tabular}
\end{table}

To examine the benefit of single-observation target acquisition, we simulate limited-FOV sensing by rendering six overlapping perspective views with a 90{\textdegree} horizontal FOV and 60{\textdegree} yaw intervals from each ERP panorama.
Grounding DINO~\cite{groundingdino} and SAM3 perform referring segmentation, followed by DA3~\cite{da3} for metric depth estimation.
The perspective baseline selects the non-empty mask with the highest grounding confidence across six views.

Table~\ref{tab:real_world_comparison} reports the number of input views and unique target acquisition (UTA).
Following standard depth evaluation metrics~\cite{chang2025cube360}, we evaluate horizontal target distance using mean absolute error (MAE) and mean absolute relative error (MARE), with the latter normalizing absolute errors by measured distances.
Both metrics are computed over the four targets uniquely acquired by both methods.

Our system achieves the same unique target acquisition rate as the six-view baseline using one panoramic observation, while reducing MAE and MARE by $40.7\%$ and $50.5\%$, respectively.
Despite high grounding confidence, the perspective baseline selects the wrong chair, suggesting that repeated limited-FOV observations alone do not guarantee correct instance discrimination.
These results demonstrate the feasibility of single-observation target acquisition and localization for robotic inspection.

\section{Conclusion}
In this letter, we introduced ROLO, a single-panorama target acquisition setting for language-guided robotic inspection, and developed OV-PRS, an ERP-native open-vocabulary referring segmentation framework.
By integrating point-guided mask proposals, dual-path semantic alignment, and learned ranking, OV-PRS enables instance-level target grounding in panoramic coordinates.
We further established OV-PanoReferSeg, a pixel-level benchmark with Base, Novel, and OOD partitions, and demonstrated improved generalization to unseen and extremely rare categories.
Real-world quadruped deployment demonstrated the feasibility of inspection target acquisition from a single initial panoramic observation without exploratory viewpoint adjustment.
Future work will extend panoramic referring segmentation to dynamic scenes and investigate more reliable instance discrimination under visual ambiguity and occlusion.

\bibliographystyle{IEEEtran}
\bibliography{references}

\begin{thebibliography}{10}
\providecommand{\url}[1]{#1}
\csname url@samestyle\endcsname
\providecommand{\newblock}{\relax}
\providecommand{\bibinfo}[2]{#2}
\providecommand{\BIBentrySTDinterwordspacing}{\spaceskip=0pt\relax}
\providecommand{\BIBentryALTinterwordstretchfactor}{4}
\providecommand{\BIBentryALTinterwordspacing}{\spaceskip=\fontdimen2\font plus
\BIBentryALTinterwordstretchfactor\fontdimen3\font minus \fontdimen4\font\relax}
\providecommand{\BIBforeignlanguage}[2]{{%
\expandafter\ifx\csname l@#1\endcsname\relax
\typeout{** WARNING: IEEEtran.bst: No hyphenation pattern has been}%
\typeout{** loaded for the language `#1'. Using the pattern for}%
\typeout{** the default language instead.}%
\else
\language=\csname l@#1\endcsname
\fi
#2}}
\providecommand{\BIBdecl}{\relax}
\BIBdecl

\bibitem{hu2016segmentation}
R.~Hu \emph{et~al.}, ``Segmentation from natural language expressions,'' in \emph{Proc. ECCV}, 2016.

\bibitem{clip}
A.~Radford \emph{et~al.}, ``Learning transferable visual models from natural language supervision,'' in \emph{Proc. ICML}, 2021.

\bibitem{yokoyama2024hm3d_ovon}
N.~Yokoyama \emph{et~al.}, ``{HM3D-OVON}: A dataset and benchmark for open-vocabulary object goal navigation,'' in \emph{Proc. IROS}, 2024.

\bibitem{ginting2024seek}
M.~F. Ginting \emph{et~al.}, ``Seek: Semantic reasoning for object goal navigation in real world inspection tasks,'' in \emph{Proc. RSS}, 2024.

\bibitem{park2023zavis}
J.~Park \emph{et~al.}, ``Zero-shot active visual search ({ZAVIS}): Intelligent object search for robotic assistants,'' in \emph{Proc. ICRA}, 2023.

\bibitem{li2026adaptive_look_around}
L.~Li \emph{et~al.}, ``Adaptive look-around: Enhancing single-view {VLN} via panoramic perception and failure-memory-guided search,'' \emph{IEEE Robotics and Automation Letters}, 2026.

\bibitem{conceptgraphs}
Q.~Gu \emph{et~al.}, ``Conceptgraphs: Open-vocabulary 3d scene graphs for perception and planning,'' in \emph{Proc. ICRA}, 2024.

\bibitem{zheng2024ops}
J.~Zheng \emph{et~al.}, ``Open panoramic segmentation,'' in \emph{Proc. ECCV}, 2024.

\bibitem{omnisam}
D.~Zhong \emph{et~al.}, ``{OmniSAM}: Omnidirectional segment anything model for {UDA} in panoramic semantic segmentation,'' in \emph{Proc. ICCV}, 2025.

\bibitem{lavt}
Z.~Yang \emph{et~al.}, ``{LAVT}: Language-aware vision transformer for referring image segmentation,'' in \emph{Proc. CVPR}, 2022.

\bibitem{lisa}
X.~Lai \emph{et~al.}, ``{LISA}: Reasoning segmentation via large language model,'' in \emph{Proc. CVPR}, 2024.

\bibitem{detris}
J.~Huang \emph{et~al.}, ``Densely connected parameter-efficient tuning for referring image segmentation,'' in \emph{Proc. AAAI}, 2025.

\bibitem{guo2026embpass}
P.~Guo \emph{et~al.}, ``{EmbPASS:} {Towards} cross-embodiment open panoramic segmentation,'' \emph{arXiv preprint arXiv:2610.03248}, 2026.

\bibitem{panoworld2026}
C.~Wang \emph{et~al.}, ``{PanoWorld}: Towards spatial supersensing in $360^{\circ}$ panorama world,'' in \emph{Proc. NeurIPS}, 2026.

\bibitem{aprs}
S.~Tang \emph{et~al.}, ``Seek to segment: Active perception for panoramic referring segmentation,'' in \emph{Proc. ECCV}, 2026.

\bibitem{cirik2020refer360}
V.~Cirik \emph{et~al.}, ``{Refer360}$^{\circ}$: A referring expression recognition dataset in $360^{\circ}$ images,'' in \emph{Proc. ACL}, 2020.

\bibitem{anderson2018vln}
P.~Anderson \emph{et~al.}, ``Vision-and-language navigation: Interpreting visually-grounded navigation instructions in real environments,'' in \emph{Proc. CVPR}, 2018.

\bibitem{arul2024vlpgnav}
S.~H. Arul \emph{et~al.}, ``{VLPG-Nav}: Object navigation using visual language pose graph and object localization probability maps,'' in \emph{Proc. IROS}, 2024.

\bibitem{bajcsy1988active}
R.~Bajcsy, ``Active perception,'' \emph{Proceedings of the IEEE}, 1988.

\bibitem{wang2024enhanced}
L.~Wang \emph{et~al.}, ``Enhanced language-guided robot navigation with panoramic semantic depth perception and cross-modal fusion,'' in \emph{Proc. IROS}, 2024.

\bibitem{wang2026panovln}
Z.~Wang \emph{et~al.}, ``{PanoVLN}: Towards effective panoramic vision-and-language navigation,'' \emph{arXiv preprint arXiv:2609.34759}, 2026.

\bibitem{qi2026unitrackpla}
P.~Qi \emph{et~al.}, ``{UniTrackPLA}: Unified panorama-language-action model for instruction-guided navigation and dynamic person tracking,'' \emph{arXiv preprint arXiv:2610.00878}, 2026.

\bibitem{dai2026thinkmatter}
G.~Dai \emph{et~al.}, ``{ThinkMatter}: Panoramic-aware instructional semantics for monocular vision-and-language navigation,'' \emph{IEEE Transactions on Image Processing}, 2026.

\bibitem{ye2019cross}
L.~Ye \emph{et~al.}, ``Cross-modal self-attention network for referring image segmentation,'' in \emph{Proc. CVPR}, 2019.

\bibitem{crf}
H.~Ding \emph{et~al.}, ``Vision-language transformer and query generation for referring segmentation,'' in \emph{Proc. ICCV}, 2021.

\bibitem{cgformer}
J.~Tang \emph{et~al.}, ``Contrastive grouping with transformer for referring image segmentation,'' in \emph{Proc. CVPR}, 2023.

\bibitem{glamm}
H.~Rasheed \emph{et~al.}, ``{GLaMM}: Pixel grounding large multimodal model,'' in \emph{Proc. CVPR}, 2024.

\bibitem{refclip}
L.~Jin \emph{et~al.}, ``{RefCLIP}: A universal teacher for weakly supervised referring expression comprehension,'' in \emph{Proc. CVPR}, 2023.

\bibitem{transvg}
J.~Deng \emph{et~al.}, ``{TransVG}: End-to-end visual grounding with transformers,'' in \emph{Proc. ICCV}, 2021.

\bibitem{glip}
L.~H. Li \emph{et~al.}, ``Grounded language-image pre-training,'' in \emph{Proc. CVPR}, 2022.

\bibitem{groundingdino}
S.~Liu \emph{et~al.}, ``{Grounding DINO}: Marrying {DINO} with grounded pre-training for open-set object detection,'' in \emph{Proc. ECCV}, 2024.

\bibitem{maskclip}
C.~Zhou \emph{et~al.}, ``Extract free dense labels from {CLIP},'' in \emph{Proc. ECCV}, 2022.

\bibitem{clipseg}
T.~L{\"u}ddecke and A.~Ecker, ``Image segmentation using text and image prompts,'' in \emph{Proc. CVPR}, 2022.

\bibitem{ovseg}
F.~Liang \emph{et~al.}, ``Open-vocabulary semantic segmentation with mask-adapted {CLIP},'' in \emph{Proc. CVPR}, 2023.

\bibitem{san}
M.~Xu \emph{et~al.}, ``Side adapter network for open-vocabulary semantic segmentation,'' in \emph{Proc. CVPR}, 2023.

\bibitem{cats}
S.~Cho \emph{et~al.}, ``{CAT-Seg}: Cost aggregation for open-vocabulary semantic segmentation,'' in \emph{Proc. CVPR}, 2024.

\bibitem{mask2former}
B.~Cheng \emph{et~al.}, ``Masked-attention mask transformer for universal image segmentation,'' in \emph{Proc. CVPR}, 2022.

\bibitem{sam}
A.~Kirillov \emph{et~al.}, ``Segment anything,'' in \emph{Proc. ICCV}, 2023.

\bibitem{sam3}
N.~Carion \emph{et~al.}, ``{SAM} 3: {Segment} anything with concepts,'' in \emph{Proc. ICLR}, 2026.

\bibitem{kirilov2026pasi}
T.~Kirilov \emph{et~al.}, ``{PASI:} {Panoramic} adaptive sliced inference for open-vocabulary instance segmentation in equirectangular panoramas,'' in \emph{Proc. ECCVW}, 2026.

\bibitem{dense360}
Y.~Zhou \emph{et~al.}, ``{Dense360}: Dense understanding from omnidirectional panoramas,'' \emph{arXiv preprint arXiv:2506.14471}, 2025.

\bibitem{jung2026panogrounder}
S.~Jung \emph{et~al.}, ``{PanoGrounder}: Bridging {2D} and {3D} with panoramic scene representations for {VLM}-based {3D} visual grounding,'' in \emph{Proc. ECCV}, 2026.

\bibitem{yu2016modeling}
L.~Yu \emph{et~al.}, ``Modeling context in referring expressions,'' in \emph{Proc. ECCV}, 2016.

\bibitem{mei2022waymo}
J.~Mei \emph{et~al.}, ``Waymo open dataset: Panoramic video panoptic segmentation,'' in \emph{Proc. ECCV}, 2022.

\bibitem{kanayama2025tof360}
H.~Kanayama \emph{et~al.}, ``{ToF-360} -- a panoramic time-of-flight {RGB-D} dataset for single capture indoor semantic {3D} reconstruction,'' in \emph{Proc. CVPRW}, 2025.

\bibitem{xian2019zero}
Y.~Xian \emph{et~al.}, ``Zero-shot learning---a comprehensive evaluation of the good, the bad and the ugly,'' \emph{IEEE Transactions on Pattern Analysis and Machine Intelligence}, 2019.

\bibitem{da360}
H.~Jiang \emph{et~al.}, ``Depth anything in $360^\circ$: Towards scale invariance in the wild,'' in \emph{arXiv preprint arXiv:2512.22819}, 2025.

\bibitem{da3}
H.~Lin \emph{et~al.}, ``Depth anything 3: Recovering the visual space from any views,'' in \emph{Proc. ICLR}, 2026.

\bibitem{chang2025cube360}
W.~Chang \emph{et~al.}, ``{CUBE360}: Learning cubic field representation for monocular panoramic depth estimation,'' \emph{IEEE Robotics and Automation Letters}, 2025.

\end{thebibliography}

\end{document}